\documentclass[letterpaper]{article}

\usepackage{aaai2027}
\usepackage[hyphens]{url}
\usepackage{graphicx}
\usepackage{amsmath}
\usepackage{amssymb}
\usepackage{booktabs}
\usepackage{multirow}
\usepackage{natbib}
\usepackage{caption}

\title{The Right Candidate, the Wrong Decision: Evidence-Calibrated Grounding}

\author{
Wentao Yao\equalcontrib\textsuperscript{\rm 1},
Jiawei Dou\equalcontrib\textsuperscript{\rm 1},
Yi Chen\textsuperscript{\rm 1,\rm 2}\corresponding,
Junsheng Zhou\textsuperscript{\rm 1}
}

\affiliations{
\textsuperscript{\rm 1}School of Computer Science and Electronic Information, Nanjing Normal University, Nanjing, China\\
\textsuperscript{\rm 2}Adolescent Education and Intelligence Support Lab.\\
winteryao7@gmail.com,
3967701570@qq.com,
\url{cs_chenyi@njnu.edu.cn},
zhoujs@njnu.edu.cn
}

\begin{document}

\maketitle

\begin{abstract}
Video temporal grounding aims to localize the temporal moment in an untrimmed video that corresponds to a natural-language query. Existing DETR-based methods commonly operate on frozen vision-language features. For highly similar actions, these static features may not retain the object, interaction, and boundary cues required for proposal decoding; thus, even a high-overlap proposal can be suppressed by a semantically similar but poorly localized candidate. We refer to this phenomenon as \emph{candidate quality--confidence mismatch}. This limitation motivates end-to-end adaptation, yet directly updating encoders changes
candidate representations and may destabilize DETR learning. We therefore propose THEMIS, a parameter-efficient end-to-end grounding framework. THEMIS introduces dual-modal evidence adapters alongside
frozen backbones to supplement localization cues through anchored residual updates. Query-conditioned FiLM enables the adapted evidence to stably participate in candidate learning, while Query-Aware Boundary-Guided Decision Calibration (QBDC) improves
backend ranking-confidence estimation. THEMIS achieves state-of-the-art results on Charades-STA and TACoS, while remaining competitive on QVHighlights.
\end{abstract}

\section{Introduction}

Video understanding has attracted increasing attention due to its applications in video retrieval, recommendation systems, and intelligent interaction. Within this area, Video Temporal Grounding (VTG) aims to localize the temporal segment in an untrimmed video that corresponds to a natural-language query.
Moment-DETR formulates moment retrieval as direct set prediction, where a compact set of learnable queries predicts temporal segments end-to-end under one-to-one Hungarian matching~\citep{lei2021momentdetr}. Recent methods improve candidate learning from complementary perspectives. QD-DETR explicitly injects query context into the video representation, SG-DETR introduces saliency-guided cross-attention together with a hybrid DETR architecture, and SDST exploits intermediate representations from a frozen video backbone through sparse--dense side tuning~\citep{moon2023qd,gordeev2026sg,pujol2025sdst}. Quality-aware scoring has also become important for proposal ranking. SDST predicts actionness as an estimate of proposal regression quality, while RGTR introduces an IoU-aware scoring head to combine localization quality with classification confidence~\citep{pujol2025sdst,sun2025rgtr}. Sim-DETR instead addresses conflicts among queries associated with semantically similar target moments through constrained query interaction and query-to-frame alignment~\citep{tang2025sim}. We study a remaining question: when a high-quality candidate coexists with a semantically similar distractor, can the final ranking score reliably select the better-localized candidate?

\begin{figure}[t]
  \centering
  \includegraphics[width=\linewidth]{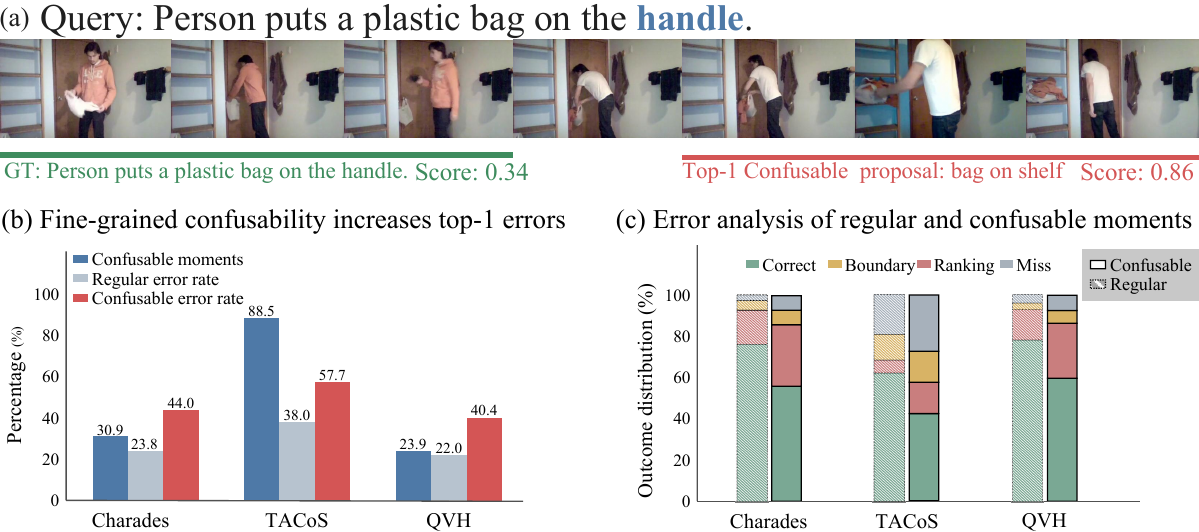}
  \caption{(a) An example of a confusable moment: although a proposal covers the ground-truth moment, a visually similar proposal receives a higher score. (b) The proportion of confusable moments across datasets and a comparison of Top-1 error rates between regular and confusable moments. We define confusable moments by a non-overlapping same-video distractor whose frozen visual-feature similarity exceeds the video-specific mean by 0.75 standard deviations (typically 0.97--0.99). (c) Error analysis of regular and confusable moments: ranking errors have a valid Top-5 but invalid Top-1; boundary errors partially overlap the target; misses have no valid Top-5.}
  \label{fig:motivation}
\end{figure}

We find that final ranking does not always select the better-localized candidate. As shown in Figure~\ref{fig:motivation}(a), for the query ``person puts a plastic bag on the handle,'' the proposal set contains a high-IoU candidate, yet the Top-1 prediction is the similar moment ``person puts the bag on a shelf.'' The two moments share the same person, scene, and bag-placement action, differing in the destination of the bag. We term this failure \emph{candidate quality--confidence mismatch}: a better-localized candidate does not necessarily receive higher final confidence. We further identify samples with highly similar, non-overlapping same-video distractors in frozen visual features as confusable moments. As shown in Figure~\ref{fig:motivation}(b--c), they occur across datasets and exhibit higher Top-1 error rates, as well as more ranking and miss errors. The similarity of frozen features limits the evidence available to distinguish candidates before proposal decoding and can be amplified by one-to-one matching. Early in training, similar queries may compete for the same target, causing unstable matching assignments across decoder layers while providing positive supervision to only a small number of candidates \citep{liu2023stable,jia2023hybrid}. Such biases are often corrected when candidate evidence is clearly distinct; however, for highly similar candidates, they are more likely to solidify into persistent ranking errors, manifested as query conflicts among similar moments in VTG \citep{tang2025sim}. Therefore, backend optimization over frozen features alone is insufficient, and constrained end-to-end adaptation is needed to supplement the evidence required to distinguish similar moments.

This observation reveals an evidence adaptation--matching stability dilemma in end-to-end DETR-based VTG. The front end needs to supplement evidence that distinguishes similar candidates, while the back end relies on stable candidate representations for matching and ranking. R$^2$-Tuning and SDST exploit intermediate features from frozen backbones through side-tuning, but cannot modify feature formation; SCADA adapts the visual backbone but does not involve one-to-one competition among DETR queries. Directly adapting the DETR front end can change both candidate representations and Hungarian assignments, causing supervision to drift during training. A constrained adaptation mechanism is therefore needed to supplement discriminative evidence while maintaining stable candidate learning.

To address this evidence adaptation--matching stability dilemma, we propose THEMIS (Temporal Hybrid Evidence Matching through Integrated Side-adaptation). THEMIS introduces a Video-Side Evidence Adapter (VSEA) and a Text-Side Evidence Adapter (TSEA) alongside frozen video and text encoders. Both adapters read intermediate representations and fuse small residual updates into the exported multi-level features consumed by the SDST grounding backend. This design supplements the representations delivered to DETR with grounding-relevant information while preserving the stability of the large pre-trained backbones. To ensure that the adapted features participate in candidate learning, we employ query-conditioned FiLM to generate layer-wise channel gates from textual representations and modulate video features before cross-modal decoding. Consequently, different query semantics can select different visual cues. Finally, QBDC builds on the shallow and deep temporal grounding memories, decoded proposal boundaries, base actionness, and query representations produced by SDST; it jointly verifies cross-layer evidence from proposal interiors and boundary contexts, and calibrates the result back into the original actionness to improve the final ranking of competing candidates.
In summary, our contributions are as follows:
\begin{itemize}
    \item We identify \emph{candidate quality--confidence mismatch} in DETR-based VTG, where a high-IoU proposal is ranked below a similar distractor due to ambiguous evidence and one-to-one competition.

    \item We propose THEMIS, a parameter-efficient end-to-end framework that supplements video and text representations through constrained side adaptation and uses query-conditioned FiLM to stably introduce the adapted evidence into proposal decoding.

    \item We integrate QBDC into THEMIS to calibrate actionness with query-aware multi-source evidence, improving proposal ranking across three benchmarks.
\end{itemize}

\begin{figure*}[t]
  \centering
  \includegraphics[width=\linewidth]{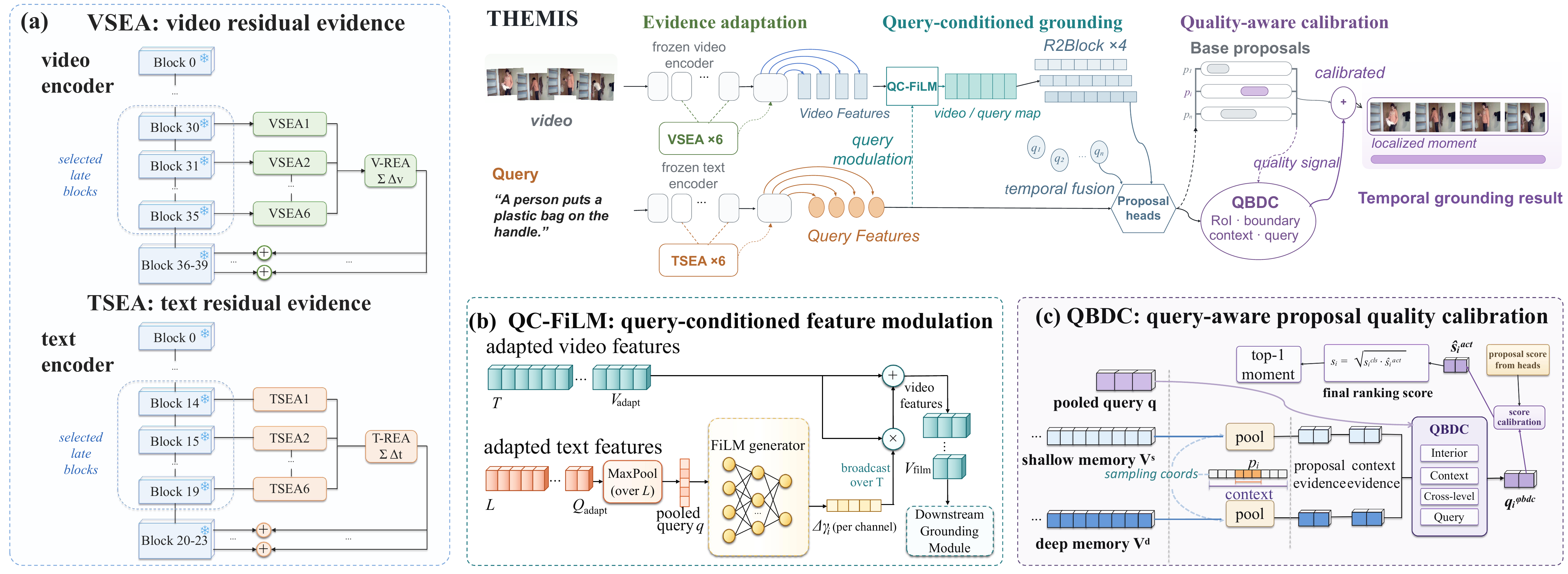}
  \caption{Overview of THEMIS. (a) VSEA and TSEA accumulate side residuals from selected intermediate layers and fuse them with exported multi-level features, preserving the frozen backbone pathway for FiLM and SDST decoding. (b) QC-FiLM uses the query to modulate video channels. (c) QBDC calibrates actionness from query, proposal, context, and multi-level evidence for final ranking.}
  \label{fig:overview}
\end{figure*}

\section{Related Work}

\paragraph{DETR-Based Video Temporal Grounding.} Moment-DETR introduced direct set prediction for video temporal grounding, using learnable queries to predict moments under one-to-one matching \citep{lei2021momentdetr}. Subsequent methods improve query--video interaction: QD-DETR injects textual context into video representations through cross-attention \citep{moon2023qd}, SG-DETR uses saliency-guided cross-attention and hybrid DETR prediction \citep{gordeev2026sg}, Sim-DETR addresses conflicts among queries for similar target moments through constrained query self-attention and query-to-frame alignment \citep{tang2025sim}. Despite these advances, reliable confidence estimation among similar candidates remains challenging.

\paragraph{Parameter-Efficient Video--Language Adaptation.} End-to-end adaptation of video foundation models is constrained by the activation memory required for long videos. PEFT reduces this cost through low-rank updates, bottleneck adapters, and spatiotemporal adapters for vision-language encoders \citep{hu2022lora,houlsby2019parameter,chen2022adaptformer,pan2022stadapter}; temporal-aware and reversible designs further scale video backbone adaptation for localization \citep{liu2024adatad,agrawal2025adatad++,gupta2025losa,zhao2023re2tal}. In VTG, R$^2$-Tuning and SDST refine frozen multi-level features in the grounding backend, whereas SCADA conditions visual backbone adaptation on language \citep{liu2024r2,pujol2025sdst,he2026scada}. However, frozen-feature side-tuning cannot revise feature formation for grounding, while language-conditioned adaptation has not addressed one-to-one competition among DETR moment queries.

\paragraph{Proposal Quality Estimation and Confidence Calibration.} Semantic relevance alone does not guarantee accurate temporal localization, motivating explicit proposal-quality estimation. SDST learns actionness from proposal-aligned RoI features \citep{pujol2025sdst}; BAM-DETR introduces quality-based ranking \citep{lee2024bamdetr}; and RGTR employs IoU-aware scoring to improve proposal ranking \citep{sun2025rgtr}. BREM further combines local boundary evolution and regional context to reduce classification--localization misalignment in temporal action detection \citep{hu2022brem}. QBDC instead re-evaluates decoded proposals using query-aware interior, expanded-context, and cross-layer grounding evidence, then fuses the resulting quality estimate with proposal actionness to calibrate ranking among competing candidates.

\section{Methods}

\subsection{Notations}

Given an untrimmed video $V$ and a natural-language query $Q$,
THEMIS predicts $N$ temporal proposals
$\mathcal{P}=\{p_i=(c_i,w_i)\}_{i=1}^{N}$, where $c_i$ and $w_i$
denote normalized center and duration. Each proposal has a
classification confidence $s_i^{\mathrm{cls}}$ and an actionness
score $s_i^{\mathrm{act}}$.

As illustrated in Fig.~\ref{fig:overview}, THEMIS combines dual-modal
side evidence adaptation, query-conditioned feature modulation, and
proposal quality calibration. The video and text backbones remain
frozen, whereas the side adapters, SDST grounding backend, and QBDC
are trainable.

\subsection{End-to-End Temporal Grounding Pipeline}
\label{sec:e2e_pipeline}

THEMIS processes video-query pairs online. Given $T$ temporal windows
with $F$ sampled frames per window and a query of $L$ tokens, frozen
backbones with trainable side adapters produce
\begin{equation}
\begin{aligned}
\widetilde{\mathbf V}
&=
\Phi_v(V;E_v,A_v)
\in\mathbb{R}^{T\times C_v},\\
\widetilde{\mathbf Q}
&=
\Phi_t(Q;E_t,A_t)
\in\mathbb{R}^{L\times C_t}.
\end{aligned}
\label{eq:adapted_features}
\end{equation}
where $E_v$, $E_t$, $A_v$, and $A_t$ denote the video backbone, text
backbone, video adapter, and text adapter, respectively.

The adapted features are processed by the SDST grounding backend,
which performs query-conditioned modulation and cross-modal temporal
modeling before DETR-style decoding~\citep{carion2020detr}.
The temporal boundaries and base ranking score are
\begin{equation}
\begin{aligned}
(t_i^s,t_i^e)
&=
\left(c_i-\frac{w_i}{2},\,c_i+\frac{w_i}{2}\right),\\
s_i^{\mathrm{base}}
&=
\sqrt{s_i^{\mathrm{cls}}s_i^{\mathrm{act}}}.
\end{aligned}
\end{equation}
The backend follows the original SDST detection objectives for
classification, regression, actionness, and auxiliary calibration.

\begin{figure}[!h]
  \centering
  \includegraphics[width=\linewidth]{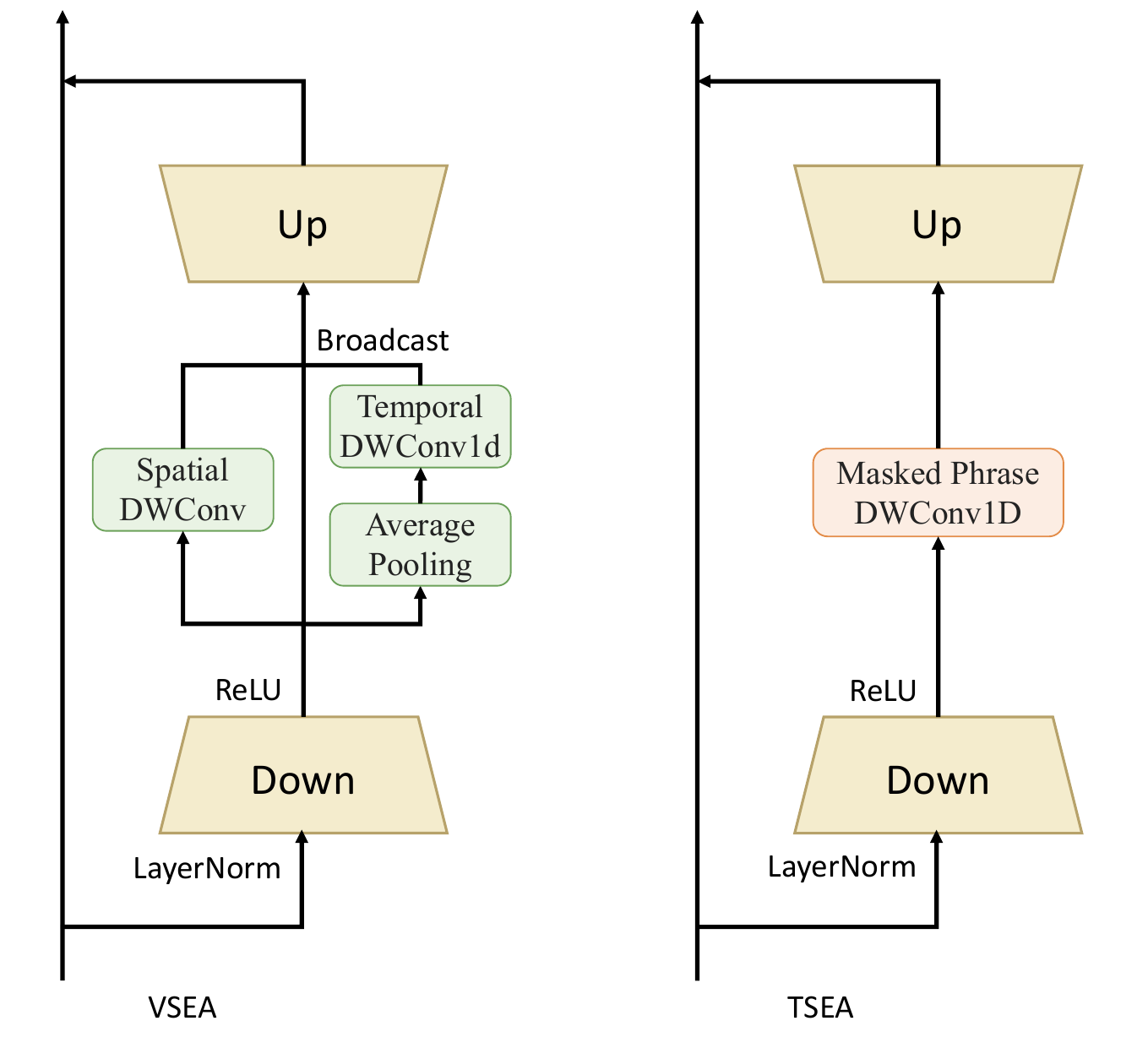}
  \caption{Modality-specific side evidence adapters. VSEA applies spatial and temporal depth-wise convolutions to non-CLS video patch features, whereas TSEA applies mask-aware phrase-level depth-wise convolution to textual tokens. Their zero-initialized residual evidence is aggregated across selected late layers and fused into each exported late-level representation.}
  \label{fig:fig_adapter}
\end{figure}

\subsection{Task-Aware Adapter Optimization}

For modality $m\in\{v,t\}$, the bottleneck side adapter is
\begin{equation}
\begin{aligned}
\operatorname{Adapter}_{m}(\mathbf{x})
&=
\mathbf{x}+sW_{\mathrm{up}}\mathcal{B}_{m}(\mathbf{z}),\\
\mathbf{z}
&=
\phi\!\left(
W_{\mathrm{down}}\operatorname{LN}(\mathbf{x})
\right),
\end{aligned}
\end{equation}
where $W_{\mathrm{down}}$ and $W_{\mathrm{up}}$ are bottleneck
projections, $\phi$ is ReLU, and $s$ is the residual scale. The
up-projection is zero-initialized, making the initial adapter an
identity mapping. The modality-specific operators are
\begin{equation}
\begin{aligned}
\mathcal{B}_{v}(\mathbf z)
&=
\mathbf z+\lambda_s\mathcal D_s(\mathbf z)
+\lambda_t\mathcal D_t(\overline{\mathbf z}),\\
\mathcal{B}_{t}(\mathbf z)
&=
\mathbf z+\lambda_p\mathcal D_p
(\mathbf z\odot\mathbf m)\odot\mathbf m,
\end{aligned}
\end{equation}
where $\mathcal D_s$, $\mathcal D_t$, and $\mathcal D_p$ are spatial,
temporal, and phrase-level depth-wise convolutions. The temporal
response is computed from spatially pooled video patches and broadcast
back to the spatial grid; $\mathbf m$ is the text attention mask.
All branch gates are initialized to zero.

\paragraph{Per-level export fusion.}
Let $\mathcal I_v$ and $\mathcal I_t$ be selected late video and text
layers. Their residual evidence is aggregated as
\begin{equation}
\Delta\mathbf V
=
\sum_{\ell\in\mathcal I_v}\Delta\mathbf V^\ell,
\qquad
\Delta\mathbf Q
=
\sum_{\ell\in\mathcal I_t}\Delta\mathbf Q^\ell.
\end{equation}
It is fused into every exported late-level representation:
\begin{equation}
\begin{aligned}
\bar{\mathbf H}_{v}^{k}
&=
\mathbf H_{v}^{k}+g_v\Delta\mathbf V,
&& k\in\{36,\ldots,39\},\\
\bar{\mathbf H}_{t}^{k}
&=
\mathbf H_{t}^{k}+g_t\Delta\mathbf Q,
&& k\in\{20,\ldots,23\},
\end{aligned}
\end{equation}
where $g_v$ and $g_t$ are learnable fusion gates.

\paragraph{VSEA supervision.}
For $i^*=\arg\max_i\operatorname{IoU}(p_i,g)$, VSEA uses oracle
boundary, reconstruction, and anchoring supervision:
\begin{equation}
\begin{aligned}
\mathcal L_{\mathrm{VSEA}}
={}&
\|p_{i^*}-g\|_1
+
1-\operatorname{GIoU}(p_{i^*},g)
+
\mathcal L_{\mathrm{recon}}\\
&+
\lambda_a\|
\operatorname{Adapter}_{v}(\mathbf x)
-\operatorname{sg}(\mathbf x)
\|_2^2,
\end{aligned}
\end{equation}
where $\mathcal L_{\mathrm{recon}}$ is the denoising reconstruction
loss inherited from the SDST backend, consisting of regression and IoU
losses that reconstruct clean ground-truth segments from noisy proposal
queries. Here, $\operatorname{sg}(\cdot)$ denotes stop-gradient, and
$\operatorname{GIoU}$ denotes generalized intersection over
union~\citep{rezatofighi2019giou}.

\paragraph{TSEA supervision.}
TSEA uses a \emph{Close-Score Ranking Loss} (CSRL) to resolve
ranking ambiguities. Let
$\rho_i=\cos(\mathbf h_i,\mathbf q)$ denote the similarity between
decoder proposal feature $\mathbf h_i$ and pooled query feature
$\mathbf q$, and define
\begin{equation}
\begin{aligned}
\mathcal P^{+}
&=\{i\mid\operatorname{IoU}(p_i,g)\geq\tau_p\},\\
\mathcal P^{-}
&=\{i\mid\operatorname{IoU}(p_i,g)<\tau_n\}.
\end{aligned}
\end{equation}
Let $i_t=\arg\max_i s_i^{\mathrm{base}}$ and
$i_o=\arg\max_i\operatorname{IoU}(p_i,g)$. CSRL is active only if
$\operatorname{IoU}(p_{i_t},g)<\tau_p$,
$\operatorname{IoU}(p_{i_o},g)\geq\tau_p$, and
$0<s_{i_t}^{\mathrm{base}}-s_{i_o}^{\mathrm{base}}\leq\delta$.
For each active sample, it is
\begin{equation}
\mathcal L_{\mathrm{CSRL}}
=
-\left[
\operatorname{LSE}_{i\in\mathcal P^+}
\left(\frac{\rho_i}{\tau}\right)
-
\operatorname{LSE}_{j\in\mathcal P^+\cup\mathcal P^-}
\left(\frac{\rho_j}{\tau}\right)
\right],
\end{equation}
where $\operatorname{LSE}$ denotes log-sum-exp. We use
$\tau_p=0.5$, $\tau_n=0.3$, $\tau=0.1$, and $\delta=0.20$; inactive
samples, or samples with an empty positive or negative set, contribute
zero loss, while active samples are weighted by their score gap without
normalization.

\paragraph{Query-conditioned FiLM.}
Inspired by feature-wise linear modulation~\citep{perez2018film}, we use
a residual scale-only FiLM variant. At grounding level $\ell$, adapted
video and text features are mapped to a shared $D$-dimensional space.
The pooled query predicts a channel-wise residual modulation:
\begin{equation}
\begin{aligned}
\mathbf q^\ell
&=
\operatorname{MaxPool}_{L}
(\mathbf Q^\ell_{\mathrm{adapt}}),\\
\Delta\boldsymbol\gamma^\ell
&=
\tanh\!\left(f^\ell_\gamma(\mathbf q^\ell)\right).
\end{aligned}
\label{eq:film_gamma}
\end{equation}
The modulation is broadcast over time and applied by
\begin{equation}
\mathbf V^\ell_{\mathrm{film}}
=
\mathbf V^\ell_{\mathrm{adapt}}
+
g^\ell
\left(
\Delta\boldsymbol\gamma^\ell
\odot
\mathbf V^\ell_{\mathrm{adapt}}
\right),
\label{eq:film}
\end{equation}
where $g^\ell$ is a learnable gate. The FiLM projections are
zero-initialized, so Equation~\eqref{eq:film} initially preserves the
adapted visual representation.

\subsection{Query-Aware Proposal Quality Calibration}

QBDC recalibrates confidence for similar candidates without changing
decoded coordinates. For proposal $p_i$, RoIAlign~\citep{he2017maskrcnn}
extracts interior features
$\mathbf r_i^u=\operatorname{RoIAlign}(\mathbf V^u,p_i)$ and
expanded-context features
$\mathbf c_i^u=\operatorname{RoIAlign}(\mathbf V^u,\tilde p_i)$
from shallow and deep memories $u\in\{s,d\}$, where
$\tilde p_i=\operatorname{Expand}(p_i,\alpha)$. With pooled query
$\mathbf q$, they provide interior, boundary-context, cross-layer,
and query evidence.

Consistent with explicit localization-confidence estimation
\citep{jiang2018iounet}, QBDC predicts an interior quality
$q_i^{\mathrm{int}}$ and applies a residual correction $\Delta_i$:
\begin{equation}
\begin{aligned}
q_i^{\mathrm{qbdc}}
&=
\sigma\!\left(
\operatorname{logit}(q_i^{\mathrm{int}})
+\lambda_f\Delta_i
\right),\\
\hat{s}_i^{\mathrm{act}}
&=
\sigma\!\left(
(1-\lambda_q)\operatorname{logit}(s_i^{\mathrm{act}})
+\lambda_q\operatorname{logit}(q_i^{\mathrm{qbdc}})
+b
\right),\\
s_i
&=
\sqrt{s_i^{\mathrm{cls}}\hat{s}_i^{\mathrm{act}}}.
\end{aligned}
\label{eq:qbdc_scoring}
\end{equation}
Here, $q_i^{\mathrm{int}}$ is predicted from
$\{\mathbf r_i^s,\mathbf r_i^d\}$, while $\Delta_i$ is computed from
$(\mathbf r_i^s,\mathbf r_i^d,\mathbf c_i^s,\mathbf c_i^d,\mathbf q)$,
and $b$ is a learnable calibration bias. Thus,
Equation~\eqref{eq:qbdc_scoring} calibrates rather than replaces the
original actionness pathway.

A boundary-aware target penalizes normalized over-coverage, boundary,
and center discrepancies, denoted by $d_i^{\mathrm{over}}$,
$d_i^{\mathrm{bnd}}$, and $d_i^{\mathrm{ctr}}$, respectively. The
training objective combines quality regression with pairwise ranking:
\begin{equation}
\begin{aligned}
y_i
&=
\operatorname{IoU}(p_i,g)
\exp\!\left(
-\lambda_o d_i^{\mathrm{over}}
-\lambda_b d_i^{\mathrm{bnd}}
-\lambda_c d_i^{\mathrm{ctr}}
\right),\\
\mathcal L_{\mathrm{QBDC}}
&=
\frac{1}{N}\sum_i
\left|q_i^{\mathrm{qbdc}}-y_i\right|\\
&\quad+
\frac{\lambda_r}{|\Omega|}
\sum_{(i,j)\in\Omega}
(y_i-y_j)
\left[\mu-\Delta q_{ij}\right]_+ .
\end{aligned}
\label{eq:qbdc_objective}
\end{equation}
Here,
$\Delta q_{ij}=q_i^{\mathrm{qbdc}}-q_j^{\mathrm{qbdc}}$,
$\Omega=\{(i,j)\mid y_i-y_j>\delta\}$, and
$[x]_+=\max(0,x)$; the pairwise term is set to zero when
$\Omega=\varnothing$.

\section{Experiments}
\label{sec:experiments}

\begin{table*}[h]
\centering
{\small
\setlength{\tabcolsep}{1.15mm}
\begin{tabular}{c|ccccc|ccccc}
\toprule
& \multicolumn{5}{c|}{test}
& \multicolumn{5}{c}{val} \\
\cmidrule(lr){2-6}
\cmidrule(lr){7-11}
\multirow{2}{*}{Method}
& R1 & R1 & mAP & mAP & mAP
& R1 & R1 & mAP & mAP & mAP \\
& @0.5 & @0.7 & @0.5 & @0.75 & Avg.
& @0.5 & @0.7 & @0.5 & @0.75 & Avg. \\
\midrule
MCN~\citep{hendricks2017mcn}
& 11.41 & 2.71 & 24.94 & 8.22 & 10.67
& -- & -- & -- & -- & -- \\
CAL~\citep{escorcia2019cal}
& 25.49 & 11.54 & 23.40 & 7.65 & 9.89
& -- & -- & -- & -- & -- \\
XML+~\citep{lei2020tvr,lei2021momentdetr}
& 46.69 & 33.46 & 47.89 & 34.67 & 34.90
& -- & -- & -- & -- & -- \\
Moment-DETR~\citep{lei2021momentdetr}
& 52.89 & 33.02 & 54.82 & 29.40 & 30.73
& 53.94 & 34.84 & -- & -- & 32.20 \\
UMT~\citep{liu2022umt}
& 56.23 & 41.18 & 53.83 & 37.01 & 36.12
& 60.26 & 44.26 & 56.70 & 39.90 & 38.59 \\
MomentDiff~\citep{li2023momentdiff}
& 58.21 & 41.48 & 54.57 & 37.21 & 36.84
& -- & -- & -- & -- & -- \\
QD-DETR~\citep{moon2023qd}
& 62.40 & 44.98 & 62.52 & 39.88 & 39.86
& 62.68 & 46.66 & 62.23 & 41.82 & 41.22 \\
MH-DETR~\citep{xu2024mhdetr}
& 60.05 & 42.48 & 60.75 & 38.13 & 38.38
& 60.84 & 44.90 & 60.76 & 39.64 & 39.26 \\
UniVTG~\citep{lin2023univtg}
& 58.86 & 40.86 & 57.60 & 35.59 & 35.47
& 59.74 & -- & -- & -- & 36.13 \\
TR-DETR~\citep{sun2024trdetr}
& 64.66 & 48.96 & 63.98 & 43.73 & 42.62
& 67.10 & 51.48 & 66.27 & 46.42 & 45.09 \\
CG-DETR~\citep{moon2026cgdetr}
& 65.43 & 48.38 & 64.51 & 42.77 & 42.86
& 67.35 & 52.06 & 65.57 & 45.73 & 44.93 \\
BAM-DETR~\citep{lee2024bamdetr}
& 62.71 & 48.64 & 64.57 & 46.33 & 45.36
& 65.10 & 51.61 & 65.41 & 48.56 & 47.61 \\
EaTR~\citep{jang2023eatr}
& -- & -- & -- & -- & --
& 61.36 & 45.79 & 61.86 & 41.91 & 41.74 \\
R$^2$-Tuning~\citep{liu2024r2}
& 68.03 & 49.35 & 69.04 & 47.56 & 46.17
& 68.71 & 52.06 & -- & -- & 47.59 \\
UVCOM~\citep{xiao2024uvcom}
& 63.55 & 47.47 & 63.37 & 42.67 & 43.18
& 65.10 & 51.81 & -- & -- & 45.79 \\
TaskWeave~\citep{yang2024taskweave}
& -- & -- & -- & -- & --
& 64.26 & 50.06 & 65.39 & 46.47 & 45.38 \\
Keyword-DETR~\citep{um2025keyword}
& 66.86 & 51.23 & 67.73 & 46.24 & 45.69
& 68.97 & 53.35 & -- & -- & 47.69 \\
MQVTG~\citep{sun2025mqvtg}
& 66.28 & 50.00 & 67.98 & 48.55 & 47.08
& 67.94 & 53.03 & 68.54 & 51.48 & 48.81 \\
SG-DETR$^\dagger$~\citep{gordeev2026sg}
& \underline{72.20} & \underline{56.60}
& \textbf{73.20} & \textbf{55.80} & \textbf{54.10}
& -- & -- & \underline{73.52} & \textbf{57.91} & \underline{55.64} \\
Flash-VTG$^\dagger$~\citep{cao2025flashvtg}
& 70.69 & 53.96 & 72.33 & 53.85 & 52.00
& 73.10 & 57.29 & 72.75 & 54.33 & 52.84 \\
SDST$^\dagger$~\citep{pujol2025sdst}
& 70.82 & 56.23 & 71.31 & 54.99 & 53.31
& \underline{73.68} & \underline{60.90}
& \underline{73.52} & 57.42 & 55.60 \\
\midrule
THEMIS$^\dagger$
& \textbf{73.35} & \textbf{57.33}
& \underline{72.55} & \underline{55.02} & \underline{53.82}
& \textbf{74.39} & \textbf{61.48}
& \textbf{74.55} & \underline{57.60} & \textbf{56.02} \\
\bottomrule
\end{tabular}
}
\caption{Temporal grounding results on the QVHighlights test and
validation splits. $\dagger$ indicates the use of InternVideo2
features. Bold and underlined values denote the best and second-best
results, respectively.}
\label{tab:main_qvhighlights}
\end{table*}

\begin{table}[!h]
\centering
{\footnotesize
\setlength{\tabcolsep}{1.25mm}
\begin{tabular}{lccc|ccc}
\toprule
& \multicolumn{3}{c|}{Charades-STA}
& \multicolumn{3}{c}{TACoS} \\
\cmidrule(lr){2-4}\cmidrule(l){5-7}
\multirow{2}{*}{Method}
& R1 & R1 & \multirow{2}{*}{mIoU}
& R1 & R1 & \multirow{2}{*}{mIoU} \\
& @0.5 & @0.7 & & @0.5 & @0.7 & \\
\midrule
Moment-DETR
& 53.6 & 31.4 & -- & 24.7 & 12.0 & 25.5 \\
UMT
& 48.3 & 29.3 & -- & -- & -- & -- \\
UniVTG
& 58.0 & 35.7 & 50.1 & 35.0 & 17.4 & 33.6 \\
QD-DETR
& 57.3 & 32.6 & -- & 36.8 & 21.1 & 35.8 \\
CG-DETR
& 58.4 & 36.3 & 50.1 & 39.6 & 22.2 & 36.5 \\
BAM-DETR
& 60.0 & 39.4 & 52.3 & 41.5 & 26.8 & 39.3 \\
TR-DETR
& 57.6 & 33.5 & -- & -- & -- & -- \\
R$^2$-Tuning
& 59.8 & 37.0 & 50.9 & 38.7 & 25.1 & 35.9 \\
SG-DETR$^\dagger$
& 70.2 & 49.5 & 59.1 & \underline{44.7} & 29.9 & 40.9 \\
Flash-VTG$^\dagger$
& 70.3 & 49.9 & -- & 41.8 & 24.7 & 37.6 \\
SDST$^\dagger$
& \underline{72.0} & \underline{52.6} & \underline{61.2}
& 44.5 & \underline{32.3} & \underline{42.2} \\
\midrule
SCADA$^*$
& 66.5 & 49.0 & 57.8 & -- & -- & -- \\
THEMIS$^{*\dagger}$
& \textbf{73.9} & \textbf{55.1} & \textbf{62.6}
& \textbf{48.3} & \textbf{34.5} & \textbf{44.0} \\
\bottomrule
\end{tabular}
}
\caption{Comparison on Charades-STA and TACoS. $\dagger$ indicates
methods using InternVideo2 features, and $*$ indicates end-to-end
methods. Bold and underlined values denote the best and second-best
results, respectively.}
\label{tab:main_charades_tacos}
\end{table}

\subsection{Experimental Setup}
\label{sec:experimental_setup}

We evaluate THEMIS on Charades-STA~\citep{gao2017tall},
TACoS~\citep{regneri2013tacos}, and
QVHighlights~\citep{lei2021momentdetr}. Charades-STA contains indoor
daily activities and tests fine-grained person--object interactions.
TACoS consists of long cooking videos with dense annotations,
emphasizing temporal boundary localization. QVHighlights contains
long open-domain videos with sparse query-dependent moments and
substantial background redundancy, testing whether the model can rank
the relevant moment above similar distractors. We follow the standard
splits and evaluation protocols. For Charades-STA and TACoS, we report
Recall@1 at IoU thresholds of 0.5 and 0.7, together with mIoU. For
QVHighlights, we report R1@0.5, R1@0.7, and moment-retrieval mAP.

We initialize THEMIS with InternVideo2~\citep{wang2024internvideo2} and
freeze its backbone blocks. We train VSEA, TSEA, query-conditioned FiLM,
the grounding decoder, QBDC, and the prediction heads using AdamW,
mixed-precision training, gradient clipping with a norm of 35, and
EMA with a decay of 0.999. Experiments are conducted on a node with
eight NVIDIA RTX A6000 GPUs (48\,GB each), using one video group per
GPU and a fixed seed of 42. We train for 50, 200, and 60 epochs on
Charades-STA, TACoS, and QVHighlights, respectively. The base learning
rate is $2.5\times10^{-4}$ on Charades-STA and $1\times10^{-4}$ on
TACoS and QVHighlights; adapter and projector learning rates are
$2\times10^{-5}$ and $1\times10^{-5}$, respectively. The corresponding
weight decays are $1\times10^{-4}$ for the grounding backend and
$0.05$ for adapter and projector parameters. For controlled ablations
and reimplemented baselines, we keep data processing, proposal numbers,
decoder configurations, and training protocols unchanged unless
otherwise specified. Results taken from prior work are reported under
their original settings. Complete hyperparameters and implementation
details, including dataset-specific sampling settings, are provided in
the supplementary material.

\subsection{Comparison with SOTA Methods}
\label{sec:sota_comparison}

We compare THEMIS with representative VTG baselines, emphasizing
DETR-style methods. Tables~\ref{tab:main_qvhighlights} and
\ref{tab:main_charades_tacos} report the results on QVHighlights and on
Charades-STA/TACoS, respectively. The latter additionally includes the end-to-end method SCADA. The
compared methods are drawn from prior VTG work
\citep{lei2021momentdetr,liu2022umt,lin2023univtg,moon2023qd,
moon2026cgdetr,lee2024bamdetr,sun2024trdetr,liu2024r2,
gordeev2026sg,cao2025flashvtg,pujol2025sdst,he2026scada}. THEMIS
achieves consistently strong performance across all three benchmarks,
including the best overall results on Charades-STA and TACoS. The gains are particularly clear at
stricter overlap thresholds and remain consistent across datasets with
different temporal characteristics. These results support our central
observation: a correct candidate must also receive a confidence score
consistent with its query relevance and localization quality.

\section{Error Analysis}

\begin{figure}[h]
  \centering
  \includegraphics[width=\linewidth]{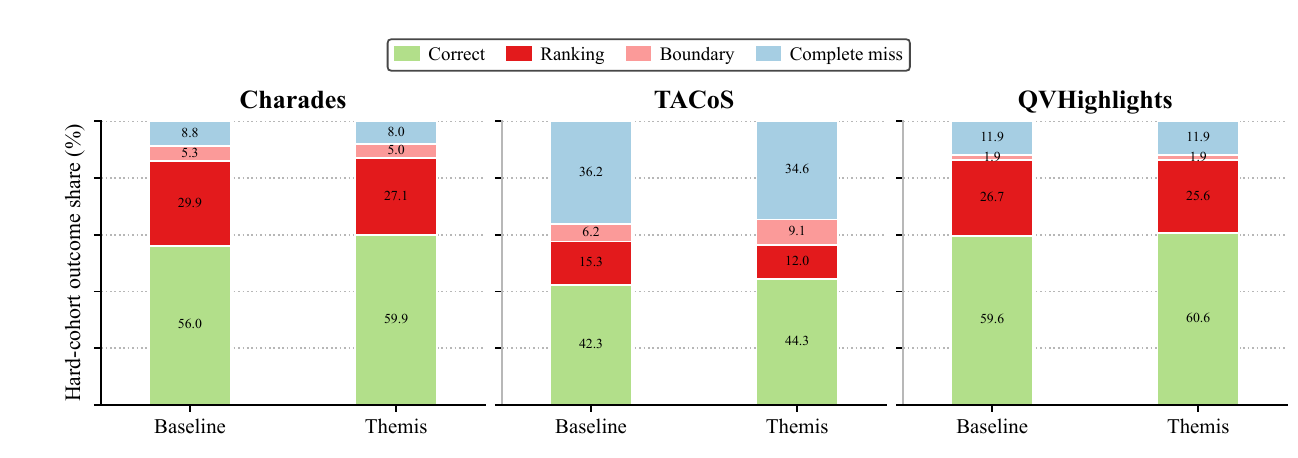}
  \caption{Four-way error breakdown on the fixed feature-defined hard cohort. Correct: Top-1 IoU $\geq 0.5$; Ranking: Top-1 miss but Top-5 hit; Boundary: no Top-5 hit and normalized mean endpoint error $<0.1$; Miss: all remaining Top-5 misses.}
  \label{fig:error_analysis}
\end{figure}

Figure~\ref{fig:error_analysis} compares the four-way error
distributions of the base SDST grounding model and THEMIS on the fixed
feature-defined hard cohort. THEMIS increases the correct proportion
and reduces ranking and complete-miss errors on Charades-STA and
TACoS, indicating that correct moments are more often promoted to the
top of the proposal ranking. On TACoS, the boundary-error share rises
because some previously missed predictions become correct, while others
shift to near-target segments with smaller endpoint deviations but
still fall below the IoU threshold. Overall, THEMIS reduces ranking
ambiguity and severe misses, improving the most important Top-1
decision.

\section{Ablation Studies}
\label{sec:ablation}

This section presents ablation studies on the evidence-learning process
of THEMIS. Unless otherwise specified, all experiments are conducted on
the Charades-STA validation set using the same training configuration
and random seed. The best results in each table are highlighted in bold.

\begin{table}[h]
\centering
{\small
\setlength{\tabcolsep}{4.0pt}
\begin{tabular}{lcccc}
\toprule
Fusion & Q-cond. & R1@0.5 & R1@0.7 & mIoU \\
\midrule
Add           &             & 65.4 & 48.6 & 57.3 \\
QD-CA         & \checkmark  & 65.5 & 47.7 & 57.1 \\
SGCA-style    & \checkmark  & 66.7 & 47.8 & 57.9 \\
SC-Gate-style & \checkmark  & 66.3 & 47.2 & 57.0 \\
QC-FiLM       & \checkmark  & \textbf{72.1} & \textbf{54.8} & \textbf{62.5} \\
\bottomrule
\end{tabular}
}
\caption{Ablation of query-conditioned fusion on Charades-STA. VSEA,
TSEA, the adapter insertion layers, and the grounding decoder are
fixed. QBDC is disabled to isolate the effect of the fusion mechanism.}
\label{tab:fusion_ablation}
\end{table}

\begin{figure}[h]
  \centering
  \includegraphics[width=\linewidth]{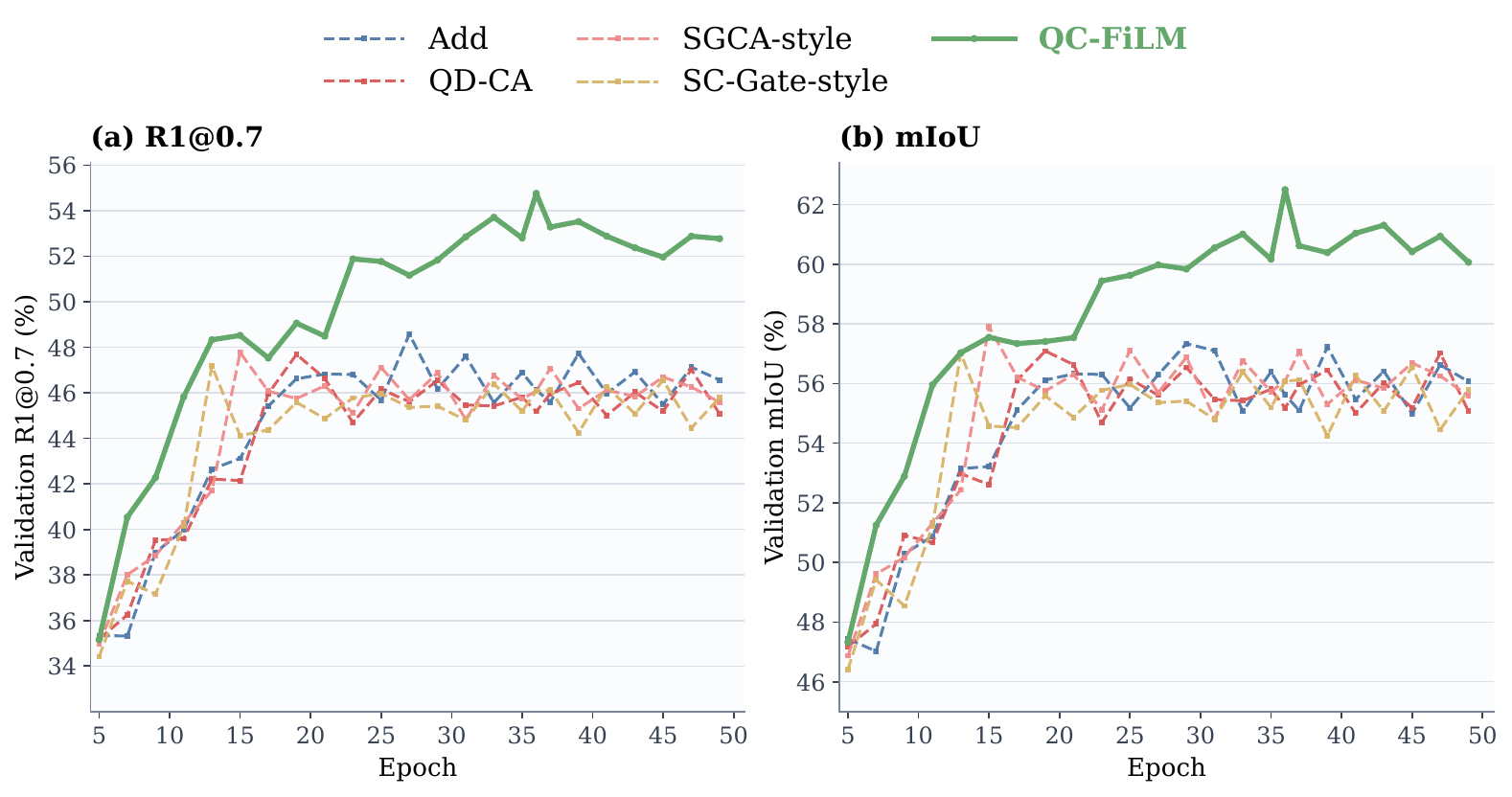}
  \caption{Validation trajectories of fusion mechanisms on
  Charades-STA: (a) R1@0.7 and (b) mIoU. QC-FiLM reaches its best
  results at epoch 36 and remains more stable than the alternative
  fusion mechanisms.}
  \label{fig:qcfilm}
\end{figure}

\paragraph{Query-Conditioned Fusion.}
We fix VSEA, TSEA, the adapter insertion layers, and the SDST grounding
decoder, and vary only the fusion mechanism before the adapted features
enter the decoder, including direct addition, cross-attention, channel
gating, and QC-FiLM. With QBDC disabled to isolate this interface,
Table~\ref{tab:fusion_ablation} shows that QC-FiLM achieves the best
results across all metrics. Figure~\ref{fig:qcfilm} further shows its
more stable optimization trajectory. We therefore adopt QC-FiLM in all
subsequent adapter ablations.

\begin{table}[h]
\centering
{\small
\setlength{\tabcolsep}{4.5pt}
\begin{tabular}{llccc}
\toprule
Video & Text & R1@0.5 & R1@0.7 & mIoU \\
\midrule
Frozen & Frozen & 70.0 & 52.5 & 60.2 \\
Serial & Serial & 68.2 & 50.4 & 58.7 \\
Frozen & Side   & 71.1 & 54.2 & 61.2 \\
Side   & Frozen & 72.0 & 54.4 & 62.5 \\
Side   & Side   & \textbf{73.9} & \textbf{55.1} & \textbf{62.6} \\
\bottomrule
\end{tabular}
}
\caption{Ablation of adapter injection strategies on Charades-STA. All
variants use QC-FiLM and the same QBDC module; only the front-end
adaptation strategy is varied. ``Frozen'' denotes the feature-based
setting without trainable encoder-side adaptation.}
\label{tab:injection_ablation}
\end{table}

\paragraph{How Should Adapters Be Integrated with the Frozen Backbone?}
All variants share the THEMIS grounding backend and differ only in
front-end adaptation. We compare the frozen feature setting with serial
and side injection in the video and text towers.
Table~\ref{tab:injection_ablation} shows that serial injection degrades
performance, whereas side injection preserves the frozen backbone
pathway while providing grounding-relevant residuals. Accordingly, the
side--side configuration achieves the best result under dual-modal
adaptation.

\begin{table}[h]
\centering
{\small
\setlength{\tabcolsep}{4.0pt}
\begin{tabular}{lccc}
\toprule
Video Adapter & R1@0.5 & R1@0.7 & mIoU \\
\midrule
Plain adapter            & 68.9 & 52.8 & 60.2 \\
TIA                      & 68.5 & 51.9 & 59.4 \\
VSEA w/o spatial branch  & 69.9 & 53.3 & 60.6 \\
VSEA w/o temporal branch & 71.8 & 52.4 & 61.3 \\
VSEA                     & \textbf{72.0} & \textbf{54.4} & \textbf{62.5} \\
\bottomrule
\end{tabular}
}
\caption{Ablation of video-side evidence adaptation on Charades-STA.
The text tower remains frozen.}
\label{tab:video_adapter_ablation}
\end{table}

\begin{table}[!h]
\centering
{\small
\setlength{\tabcolsep}{4.0pt}
\begin{tabular}{lccc}
\toprule
Text Adapter & R1@0.5 & R1@0.7 & mIoU \\
\midrule
Plain adapter & 69.3 & 52.8 & 60.1 \\
LoRA          & 69.8 & 52.8 & 60.5 \\
TSEA w/o CSRL & 69.7 & 53.5 & 60.4 \\
TSEA          & \textbf{71.1} & \textbf{54.2} & \textbf{61.2} \\
\bottomrule
\end{tabular}
}
\caption{Ablation of text-side evidence adaptation on Charades-STA.
The video tower remains frozen.}
\label{tab:text_adapter_ablation}
\end{table}

\paragraph{Modality-Specific Design.}
Adapter structures should reflect the distinct roles of the two
modalities in VTG. The video pathway requires semantic and temporal
enhancement, whereas the text pathway should preserve the
discriminative objects, actions, and relations in a query. With the
other tower frozen, we compare representative adapter designs with
VSEA and TSEA. As shown in Table~\ref{tab:video_adapter_ablation}, both
the spatial and temporal branches contribute to VSEA.
Table~\ref{tab:text_adapter_ablation} further demonstrates that TSEA,
together with CSRL and its anchored residual constraint, provides the
strongest text-side adaptation.

\begin{figure}[!h]
  \centering
  \includegraphics[width=\linewidth]{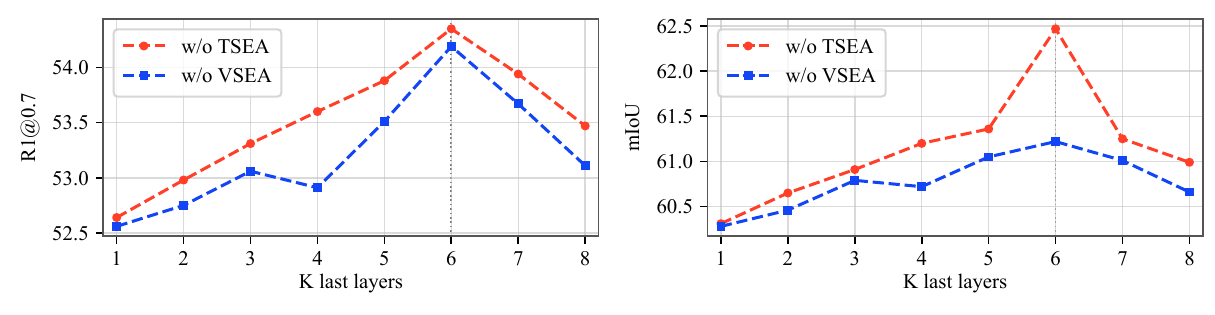}
  \caption{Ablation of the number of late adapter levels $K$ on
  Charades-STA. Both metrics peak at $K=6$.}
  \label{fig:k}
\end{figure}

\begin{table}[!h]
\centering
{\small
\setlength{\tabcolsep}{4.0pt}
\begin{tabular}{llccc}
\toprule
VSEA Layers & TSEA Layers & R1@0.5 & R1@0.7 & mIoU \\
\midrule
Early: 0--5     & Early: 0--5   & 69.9 & 52.9 & 60.9 \\
Middle: 15--20  & Middle: 7--12 & 71.6 & 53.8 & 61.8 \\
Late: 30--35    & Late: 14--19  & \textbf{73.9} & \textbf{55.1} & \textbf{62.6} \\
\bottomrule
\end{tabular}
}
\caption{Ablation of adapter placement on Charades-STA. Both VSEA and
TSEA use six adapter layers.}
\label{tab:adapter_placement}
\end{table}

\paragraph{Number and Placement of Adapter Levels.}
The final four frozen blocks provide the multi-level representations
directly used by the grounding backend for cross-modal refinement and
proposal decoding; we therefore keep them unchanged and count $K$
backward from the preceding layer. Too many adapter levels introduce
stronger residual perturbations, whereas shallow layers contain less
query-discriminative semantics. As shown in Figure~\ref{fig:k}, both
metrics peak at $K=6$. With six levels fixed,
Table~\ref{tab:adapter_placement} further shows that late intermediate
adaptation performs best. We therefore adapt Blocks 30--35 in the video
tower and Blocks 14--19 in the text tower.

\begin{table}[!h]
\centering
{\footnotesize
\setlength{\tabcolsep}{3pt}
\begin{tabular}{@{}lccc@{}}
\toprule
Calibration Evidence & R1@0.5 & R1@0.7 & mIoU \\
\midrule
Base score (w/o QBDC)       & 72.1 & 54.8 & 62.5 \\
Candidate evidence only     & 73.3 & 55.0 & 62.5 \\
w/o boundary context        & 73.4 & 55.0 & 62.4 \\
w/o cross-layer evidence    & 73.3 & 54.8 & 62.5 \\
w/o query conditioning      & 73.1 & 54.9 & 62.4 \\
Full QBDC                   & \textbf{73.9} & \textbf{55.1} & \textbf{62.6} \\
\bottomrule
\end{tabular}
}
\caption{Ablation of the evidence used by QBDC on Charades-STA. All
non-QBDC components are unchanged. ``w/o'' denotes removal of the
corresponding evidence from Full QBDC.}
\label{tab:qbdc_ablation}
\end{table}

\paragraph{Query-Aware Quality Calibration after Proposal Decoding.}
We keep all non-QBDC components fixed and compare the base score,
candidate-only calibration, and leave-one-out variants without boundary
context, cross-layer evidence, or query conditioning. As shown in
Table~\ref{tab:qbdc_ablation}, candidate evidence improves both recall
metrics while maintaining mIoU, suggesting that proposal-interior
features mainly improve ranking, while additional evidence benefits
localization quality. Full QBDC achieves the best results across all
metrics, improving the base score by 1.8, 0.3, and 0.1 points in
R1@0.5, R1@0.7, and mIoU, respectively. All reduced variants underperform
Full QBDC, indicating joint contributions from boundary context,
cross-layer evidence, and query conditioning. Since QBDC does not modify
decoded coordinates at inference, these gains reflect confidence
calibration rather than additional boundary regression.

\section{Conclusion}

We studied a recurring failure in DETR-based video temporal grounding:
the correct candidate may be generated but ranked below a similar
distractor. Frozen features can miss the object, interaction, and
boundary cues needed to distinguish such moments, while one-to-one
matching may reinforce an early preference for a poorly localized
candidate. We therefore proposed THEMIS, a parameter-efficient
end-to-end framework that combines constrained dual-modal side
adaptation, query-conditioned FiLM, and proposal quality calibration.
THEMIS supplements discriminative evidence while preserving backbone
stability, then recalibrates confidence from proposal, boundary,
contextual, and cross-layer evidence. Experiments on Charades-STA,
TACoS, and QVHighlights show consistent gains, including
state-of-the-art results on Charades-STA and TACoS.

\section*{Acknowledgments}

This work is supported by the National Natural Science Foundation of China (Nos. 62377029 and 62407021), the Frontier Technologies R\&D Program of Jiangsu (BF2024076), and the Adolescent Education and Intelligence Support Laboratory.

\bibliography{aaai2027}


\end{document}